%% file: main_arxiv.tex
\documentclass[runningheads]{llncs}
\usepackage[T1]{fontenc}
\usepackage{graphicx}
\usepackage{amsmath}
\usepackage{orcidlink}
\usepackage{booktabs}
\usepackage{amssymb}    
\usepackage{bm}        
\usepackage{hyperref}
\usepackage{doi}
\usepackage{soul}
\usepackage{algpseudocode}

\newcommand{\xbar}{\bar{\bm{x}}}

\usepackage{xcolor}
\usepackage{algorithm}
\usepackage{algpseudocode}
\usepackage{adjustbox}
\usepackage{tikz}
\usetikzlibrary{arrows.meta}
\usetikzlibrary{shapes.geometric}
\tikzset{
    marker/.style={
        draw,
        thick,
        minimum size=6mm,
        inner sep=0pt
    }
}
\newsavebox{\bchmbox}
\usepackage{graphicx}  
\usepackage{wrapfig}

\begin{document}
\title{Effect of genuine diversity-driven multiobjectivisation of individual-level operator selection in single-objective SHADE} 
\titlerunning{Effect of diversity-driven multiobjectivisation in single-objective SHADE}
\author{M\u{a}d\u{a}lina Andreea Mitran (Ene)\inst{1}\orcidlink{0000-0002-7946-7054} \and
Daniela Zaharie\inst{1}\orcidlink{0000-0003-3388-6058} \and\\
Fabio Caraffini\inst{2}\orcidlink{0000-0001-9199-7368} \and
Anna V. Kononova\inst{3}\orcidlink{0000-0002-4138-7024}}
\authorrunning{M. Mitran et al.}
\institute{Department of Computer Science, West University of Timisoara, Romania\\
\email{\{madalina.mitran,daniela.zaharie\}@e-uvt.ro} \and
Department of Computer Science, Swansea University, UK
\email{fabio.caraffini@swansea.ac.uk}\\
\and
LIACS, Leiden University, The Netherlands\\
\email{a.kononova@liacs.leidenuniv.nl}}
\maketitle              % typeset the header of the contribution
\begin{abstract}

Differential Evolution algorithms are susceptible to premature population convergence due to loss of diversity. Although adaptive operator selection can mitigate this issue, balancing fitness improvement and diversity preservation remains challenging. This paper proposes a genuine multiobjectivisation approach to individual-level operator selection within SHADE, treating fitness and diversity improvements as separate objectives rather than combining them through fixed weights, as in the Compass mechanism. Operators are selected from a non-dominated set using six multicriteria decision-making (MCDM) methods and an adaptive variant. The approach is evaluated in bound-constrained optimisation using 13 boundary constraint handling methods, investigating the effects of operator selection, portfolio composition and conflict between objectives. Results show that the best configurations significantly outperform uniform allocation and every fixed configuration on 16 of 24 benchmark functions from the BBOB suite, and that an MCDM-based configuration ranks first on 16 functions, Compass on 7 and a fixed configuration on one. Smaller portfolios perform best, and fitness-diversity conflict depends strongly on the problem landscape. 
Overall, the findings highlight the potential benefits of genuine multiobjectivisation, particularly for multimodal optimisation.

\end{abstract}

\section{Introduction}\label{sec:intro} %- done by Anna, please check
Differential Evolution (DE)~\cite{storn1997differential} can be prone to population collapse onto a very narrow region of the search space of not necessarily optimal quality. In other words, loss of population diversity can lead to performance issues in DE. Various diversification mechanisms~\cite{bib:DEExtraMove,bib:zhang2009} have therefore been introduced to address this. They are successful typically if the introduction of new diverse solutions is sufficiently balanced against possible performance drops due to defocusing the search from exclusively aiming for better fitness values -- a variant of the well-known exploration--exploitation dilemma~\cite{EibenSmith}.\\
It has been shown that SHADE, with its mechanism of control parameter adaptation, is competitive on its own~\cite{Tanabe2013}, while also forming a suitable basis for further adaptations of operator selection at an \textit{individual level}~\cite{Boks}, \textcolor{black}{following previous approaches tested in JADE-like frameworks \cite{Cheng2015}}. The further advantage of~\cite{Cheng2015,Boks} comes from using the Compass mechanism proposed in~\cite{bib:compass}, which balances improvement of the objective function against contribution to the positional diversity of the population through a weighted vectorial sum of the two contributions. We claim that this can be seen as a case of \textit{multiobjectivisation}~\cite{Knowles2001}, where positional diversity acts as a helper objective~\cite{Jensen2004}, alongside fitness improvement with respect to the parent solution. However, the Compass collapses the multiobjectivised problem back to the single-objective setting by combining the two objectives using fixed weights. In this study, we instead retain fitness and diversity improvement as separate objectives and explicitly consider the trade-offs between them during operator selection -- we refer to this as \textit{genuine multiobjectivisation}. This approach is more flexible, since different landscapes may require different compromises between fitness and diversity improvement, while no information on setting those weights is available beforehand.\\
Just like the Compass itself, the multiobjectivised variants considered here are used as a service tool for individual-level operator selection: the underlying optimisation problem remains \textit{single-objective} and is solved by SHADE.\\ 
\textit{No} extra function evaluations are needed: each individual applies one portfolio operator, its trial is evaluated once, and each operator used in a generation is assessed by the mean gains of its trials. One member of the resulting non-dominated set is picked by one of six established multi-criteria decision-making (MCDM) rules~\cite{Miettinen1998,Wang2017}.
Additionally, we propose an adaptive MCDM variant that chooses among these six approaches based on heuristic rules. As we are interested in \textit{bound-constraint optimisation}, we study the proposed multiobjectivised selection approach using boundary constraint handling methods (BCHMs) as the portfolio of operators, considering 13 BCHMs identified in a prior literature study~\cite{biedrzycki2019bound,Mitran2024a}. We additionally investigate the effect of portfolio size and the contribution of individual BCHMs to the portfolio. To understand the role played by multiobjectivisation itself, we monitor the evolution of conflict between the fitness and diversity objectives during the search.\\
The results allow us to assess the effect of genuine multiobjectivisation against SHADE with Compass and without individual-level operator adaptation, compare the considered MCDM approaches, study the effect of operator portfolio composition and size, and investigate how conflict between fitness and diversity evolves during the search. Results point to potential benefits of the proposed extension for multimodal landscapes. Interestingly, adding further adaptations to an already highly adaptive algorithm \textit{does not trivialise} its functioning.\\ %existing adaptive mechanisms.
\textcolor{black}{Our approach extends \cite{Boks} and earlier work on Adaptive Operator Selection (AOS) in DE, such as ensembles of operators \cite{mallipeddi2011differential}. Unlike \cite{Cheng2015}, which selects among four fixed DE mutations via individual-level Pareto dominance, we build on SHADE, apply dominance to configuration-level mean gains with MCDM-based rewards and adaptively select BCHMs within portfolios of various sizes.}

\section{Related work}
\textbf{A. SHADE with individual-level adaptive operator selection.} SHADE \cite{Tanabe2013} is a state-of-the-art adaptive version of the DE algorithm~\cite{storn1997differential} for continuous optimisation~\cite{back2023evolutionary}, which builds on predecessors such as jDE \cite{brest2006self}, SADE \cite{SADE} and JADE \cite{bib:zhang2009}. It tunes the mutation scaling factor $F$ and the crossover rate $CR$ using memory slots that store successful parameter settings. In each generation, every individual randomly selects a memory slot, samples $CR$ from a Gaussian distribution and $F$ from a Cauchy distribution centred on the stored values, and uses these values to generate its trial vector. 

\begin{algorithm}[!t]
\scriptsize
\caption{A single generation of SHADE with individual-level AOS~\cite{Boks}}
\label{alg:aos}
\begin{algorithmic}[1]
\Require $X=\{\bm x_1,\dots,\bm x_{NP}\}$, $p_k$, $q_k$, $\bm M^{F}_k$, $\bm M^{CR}_k$ \Comment{\textnormal{$\forall k \in\{1,\dots,K\}$}}
\State assign configurations to each $x_i$ by roulette wheel on $(p_1,\ldots,p_K)$ and fill all $I_k$; 
\For{each configuration $k\in K$}
    \If{$I_k\neq\emptyset$}
        \State $u_k\gets\mathbf 1$\Comment{$\mathbf{u}_k$ values are initially null in a generation.}
    \EndIf
\EndFor
\State $\xbar\gets$ mean of $X$

\For{each configuration $k$ with $u_k=1$}
    \For{each individual $i\in I_k$}
   \State sample $F_i$, $CR_i$ from $\bm M^{F}_k$, $\bm M^{CR}_k$\Comment{As in SHADE\cite{Tanabe2013}}
   \State \label{algStep:trial}  $\bm y_i\gets$ trial of $\bm x_i$ by $(m_k , c_k)$ + BCHM \Comment{$f(y_i)$ is computed and stored}  
   \State \label{algStep:deltaf}$\Delta f_i\gets f(\bm x_i)-f(\bm y_i)$  
   \State \label{algStep:deltad}$\Delta d_i\gets\|\bm y_i-\xbar\|-\|\bm x_i-\xbar\|$
   \EndFor
\EndFor
   \For{each $x_i\in X$} 
         \State \label{algStep:V} $\bm V_i\gets \Bigl(\tfrac{\Delta d_i}{\Delta d_{\max}},\ \tfrac{\Delta f_i}{\Delta f_{\max}}\Bigr)$ \Comment{$\Delta f_{max}=\underset{i\in \{1,2\dots,NP\}}{max}\Delta f_i$, $\Delta d_{max}=\underset{i\in \{1,2\dots,NP\}}{max}\Delta d_i$}
        \State \label{algStep:c} 
        $c_i\gets\bm V_i^T\bm C-\min_{j}\bm V_j^T\bm C$
        \Comment{$\bm C = \left(\frac{\sqrt{2}}{2}, \frac{\sqrt{2}}{2}\right)$}
    \EndFor
\For{each $k\in K$}
    \State\label{algStep:reward} %$r_k\gets\underset{i\in \{1,2,\dots,|I_k|\}}{\max c_i}$
    $r_k\gets\max\{c_i|i\in \{1,2,\dots,|I_k|\}\}$

\State\label{algStep:q} $q_k\gets q_k+u_k\,\alpha\,(r_k-q_k)$;\Comment{$\alpha,\beta\in(0,1]$ }
\State\label{algStep:p} $p_k\gets p_k+\beta\,(p_k^{\ast}-p_k)$\Comment{$p_k^{\ast}=\frac{2}{3}$ if $k$ has highest $q_k$, $p_k^{\ast}=\frac{1}{3(|K|-1)}$ otherwise (see \cite{Boks})}
%\Comment{$p_k^{\ast}=1-(K-1)p_{\min}$ if $k$ has highest $q_k$, $p_k^{\ast}=p_{\min}$ otherwise}
\State update $\bm M^{F}_k$ and $\bm M^{CR}_k$\Comment{As in SHADE\cite{Tanabe2013} (considers $\Delta f_i>0$ only)}

\EndFor
\State Update $X$ \Comment{$\bm x_i\gets\bm y_i$ \textbf{if} $f(\bm y_i)<f(\bm x_i)$, $i=1,\dots,NP$}
\If{$f(\bm x_{\mathrm{worst}})-f(\bm x_{\mathrm{best}})  \label{algstep:prem}<\varepsilon$}\Comment{$\varepsilon = 10^{-9}$} \cite{Boks}  
%DZ I removed <  from the comment
    \State re-initialise $X$, $p_k$, $q_k$, $\bm M^{F}_k$ and $\bm M^{CR}_k$\Comment{restart}
\EndIf
\end{algorithmic}
\end{algorithm}

While SHADE adapts control parameters, it does not adapt the operators: the same mutation and crossover operators are applied to every individual throughout the run. AOS removes this restriction: given a portfolio of operators, it maintains a selection probability for each operator, assigns credit based on the progress achieved by the trials it produced and updates the probabilities to favour operators with higher accumulated credit~\cite{Boks}.
The framework \cite{Boks} applies such AOS logic to SHADE at the \textit{individual level}, selecting variation operators after each generation from a portfolio of $K$ mutation–crossover pairs $(m,c)$. One generation (Alg.~\ref{alg:aos}) starts with associating each $i^{th}$ individual of the population $X=\{x_1,\dots,x_{NP}\}$
with a configuration $k\in K$ with probability $p_k$ (initialised to $1/K$) through roulette-wheel, 
so higher-$p_k$ configurations are selected more often and can be assigned to multiple individuals. A configuration is active (flagged with $u_k=1$) if used by at least one individual during the generation ($u_k=0$ otherwise). Adaptation is \textit{configuration-specific}: each configuration $k$ has memories $\bm M^{F}_{k}$ and $\bm M^{CR}_{k}$ with $H=\max(NP/K,10)$ slots, initialised to $0.5$. If $I_k$ is the set of individuals assigned to configuration $k$, each $x_i\in I_k$ is crossed over with its mutant vector, which is previously corrected with BCHM  if necessary, to form a feasible trial vector $y_i$ using the SHADE parameter adaptation, but with configuration-specific memories (Alg.~\ref{alg:aos} step~\ref{algStep:trial}). 
The Compass credit~\cite{bib:compass} is computed for each individual by combining contributions from its fitness and diversity improvements relative to the target vector (Alg.~\ref{alg:aos} steps~\ref{algStep:deltaf}, \ref{algStep:deltad}), which are first normalised by the largest absolute generation improvements, $\Delta f_{\max}$ and $\Delta d_{\max}$, to form 
$V_i$ (Alg.~\ref{alg:aos} step~\ref{algStep:V}). \textcolor{black}{The positional diversity measure of \cite{Boks2021} is kept. It is a measure of the change in the distance to the population centroid and quantifies how far a trial moves rather than its contribution to the diversity of the whole population. Other diversity measures are left for future work}. $V_i$ is then projected onto $\bm C=(\cos\Theta,\sin\Theta)$ with $\Theta=\pi/4$ to weight fitness and diversity equally (Alg.~\ref{alg:aos} step~\ref{algStep:c}). Note that the obtained credits $c_i$ are shifted so that the minimum value is zero.
For configuration $k$, the ``extreme reward'' $r_k$ is the maximum credit among individuals in $I_k$ (Alg.~\ref{alg:aos} step~\ref{algStep:reward}). The rewards are accumulated into a quality value $q_k$ (initialized with $0$), which adaptive pursuit \cite{thierens_adaptive_2005} converts into next-generation probabilities $p_k$ (Alg.~\ref{alg:aos} steps~\ref{algStep:q}, \ref{algStep:p}). If a configuration is not used in a generation, its quality remains the same. Probabilities reset to $1/K$ when the quality is not positive.
In~\cite{Boks}, each SHADE memory is updated per configuration using only positively credited individuals. Credit-weighted arithmetic and Lehmer means align parameter adaptation with operator selection. Step~\ref{algstep:prem} of Alg.~\ref{alg:aos} monitors premature convergence; if detected, the population and all parameters are reinitialised uniformly at random. A complete run ends when the maximal 
evaluation budget is exhausted, or target fitness is met.

\begin{table}[!t]
\centering
\scriptsize
\setlength{\tabcolsep}{3pt}
\caption{All BCHMs act on the infeasible trial
$\bm y_i$; $y_i^{j}$ is a component violating $[a^{j},b^{j}]$, $\Omega=[\bm a,\bm b]$ is the feasible domain,
$\bm x_{\mathrm{base}}$ is the base vector of mutation ($\bm x_{r_1}$ for rand/1, $\bm x_{\mathrm{best}}$ for best/1, $\bm x_i$ for target-to-best/2), the corrected trial is $c(\cdot)$. See also Fig.~\ref{fig:bchm-det}.}
\label{tab:bchm}
\begin{tabular}{@{}llp{8.3cm}@{}}
\toprule
\textbf{ID} & \textbf{Name} & \textbf{Meaning of the correction} \\
\midrule
DP & Death penalty & no repair; $f(\bm y_i)\leftarrow f_{\max}$ if $\bm y_i\notin\Omega$, so selection rejects the trial\\
PR & Projection & $c(y_i^{j})\leftarrow$ the violated bound\\
RS & Resampling & repeat mutation until feasible (use PR if not feasible after $100$ trials)\\
RI & Reinitialisation & $c(y_i^{j})\sim\mathcal U(a^{j},b^{j})$\\
RF & Reflection & $c(y_i^{j})\leftarrow2a^{j}-y_i^{j}$ or $2b^{j}-y_i^{j}$, repeated until feasible\\
WR & Wrapping & toroidal re-entry from the opposite bound\\
TR & Transformation & smooth CMA-ES boundary transformation~\cite{HansenGitHub}\\
RB & Rand base & $c(y_i^{j})$ 
uniformly sampled between the violated bound and $x_{\mathrm{base}}^{j}$\\
MB & Midpoint base & $c(y_i^{j})\leftarrow$ midpoint of the violated bound and $x_{\mathrm{base}}^{j}$\\
MT & Midpoint target & $c(y_i^{j})\leftarrow$ midpoint of the violated bound and $x_i^{j}$\\
PM & Projection to midpoint & the whole infeasible vector contracted towards the domain midpoint until feasible\\
PB & Projection to base & the whole infeasible vector contracted towards $\bm x_{\mathrm{base}}$ until feasible\\
CO & Conservatism & infeasible vector replaced by $\bm x_{\mathrm{base}}$\\ 
\bottomrule
\end{tabular}
\end{table}

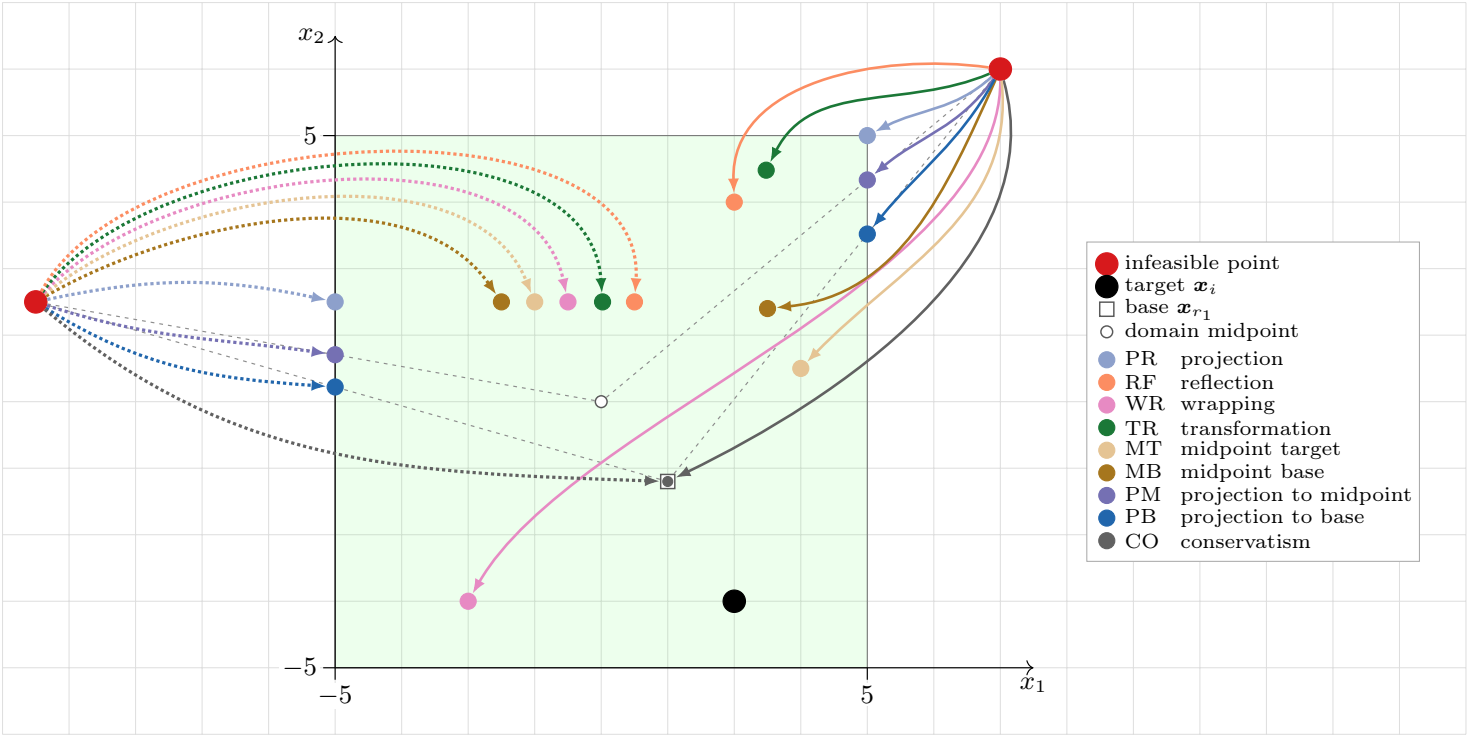
\begin{figure}[!t]
\centering
\scalebox{0.55}{
\input{bchm_det_tikz_new}}
\vspace{-2mm}
\caption{Visualisation of the effect of the \textit{deterministic component-level} BCHMs on two infeasible points:  violating one (dotted arrows) or two (solid arrows) bounds of the feasible domain $[-5,5]^2$. The effect of the CO application coincides with the base.  
}
\label{fig:bchm-det}
\end{figure}

\noindent\textbf{B. Bound constraint handling methods.}
In this study, BCHM is the third adaptively selected configuration component. In DE, mutation is the operator that produces infeasible vectors (mutants with at least one component outside the feasible domain), and such mutants can be frequent~\cite{Kononova2021box}. How they are treated changes the performance of DE~\cite{Boks2021}, its population diversity~\cite{TIOBR} and its structural bias~\cite{Caraffini2019}, and the effect grows with the dimension~\cite{TIOBR}. Table~\ref{tab:bchm} lists the 13 BCHMs included in this study (formulas are available in the Supplementary Material \footnote{Code and Supplementary Material: \url{https://github.com/madalinami/EMO2027}}). 
Fig.~\ref{fig:bchm-det} illustrates the differences between the corrections induced by nine BCHMs in the case of a 2-dimensional domain. %}

\section{Multiobjectivising the framework}\label{sec:extension}
We extend \cite{Boks} in two ways. First, instead of fixing the BCHM, we adaptively select it from a portfolio $\mathcal{BCHM}$, here composed of subsets of the 13 operators in Table~\ref{tab:bchm}. Hence, a configuration becomes a triple $(m,\text{bin},bchm)$ with $m\in\mathcal{M}=\{\text{rand/1},\ \text{best/1},\ \text{target-to-best/2}\}$, while bin is the (only) binomial crossover (which is widely used). The configuration space has size $|\mathcal{M}|\cdot|\mathcal{BCHM}| = 39$. 
Second, we replace Compass credit with an explicit two-objective, configuration-level scheme: rather than projecting fitness and diversity gains onto a fixed needle (as in Alg.~\ref{alg:aos} step~\ref{algStep:c}), we compare active configurations each generation via Pareto dominance~\cite{Deb2001} on both objectives and base the reward on the resulting Pareto front approximation.

\subsection{Objectives, Pareto front approximation and membership reward}
Pareto dominance is also used in %DZ already appears in %DZ work of 
\cite{Boks}, but as an individual-wise credit: the credit of an individual is the number of other individuals it dominates in the $(\Delta d,\Delta f)$ plane, a scalar that is then aggregated into a reward and turned into selection probabilities. The present work instead applies dominance at the configuration level by using averaged fitness and diversity gains as defined in Eq.~\ref{eq:phidelta}, both to be maximised:
\begin{equation}\label{eq:phidelta}
\phi_k=\frac{1}{|I_k|}\sum_{i\in I_k}\Delta f_i,\qquad
\delta_k=\frac{1}{|I_k|}\sum_{i\in I_k}\Delta d_i,
\end{equation}

\textcolor{black}{For rejected trials under DP, the $\Delta d_i$ should be set to $0$.}
\textcolor{black}{Since a configuration in use receives from one to $NP$ individuals, $\phi_k$ and $\delta_k$ might be means over samples of disparate sizes (see Suppl. Material). We leave aggregations that account for sample size and gain variability to future work.}

The active configurations are compared by Pareto dominance with respect to $(\phi,\delta)$. The non-dominated ones form the Pareto front approximation $\mathcal{P}$ (an approximation, because $\phi_k$ and $\delta_k$ are estimated from the trials of a single generation), and the reward of a configuration is determined solely by its position relative to $\mathcal P$. More specifically, a multi-criteria rule (Section~\ref{sec:selection}) selects one member $k^\star\in\mathcal P$, and the reward (Eq.~\ref{eq:rpareto}) \textcolor{black}{also credits the non-selected members of $\mathcal P$, so that they keep accumulating quality and can become the preferred configuration in later generations.} This reward replaces Compass credit and its extreme reward (Alg.~\ref{alg:aos}):
\begin{equation}\label{eq:rpareto}\small
r_k=\begin{cases}
1 & \text{if } k=k^\star,\\
\tfrac12 & \text{if } k\in\mathcal P\setminus\{k^\star\},\\
0 & \text{otherwise (dominated or unused).}
\end{cases}
\end{equation}

\subsection{Selection from the Pareto front}\label{sec:selection}
Each of the seven MCDM rules considered (Table~\ref{tab:rules}) chooses $k^\star$ from $\mathcal P$. Let $o_{\min}$ and $o_{\max}$ be the smallest and largest value of objective $o\in\{\phi,\delta\}$ over $\mathcal P$. As $\phi$ and $\delta$ differ by several orders of magnitude, %each rule first brings the two objectives to a common scale. 
they are scaled,  i.e. $o_k$ is replaced with $(o_k-o_{\min})/(o_{\max}-o_{\min})$ and with $1$ if $o_{\max}=o_{\min}$.
In these coordinates, the ideal of the front is $(1,1)$ and the nadir $(0,0)$. The rules that weigh the objectives use $\bm w=(w_\phi,w_\delta)$, 
$w_\phi=w_\delta=0.5$, thus no rule favours $\phi$ or $\delta$ a priori.

\begin{table}[!t]
\centering
\scriptsize
\caption{The MCDM rules used for selection from the front: the front member returned by the method, whether it needs %DZ the 
weights %DZ $\bm w$ 
and whether it can return an extreme member of the front (a member optimal on one objective) when interior members exist.}
\label{tab:rules}
\small
\renewcommand{\arraystretch}{0.9} 
\setlength{\tabcolsep}{4pt}
\begin{adjustbox}{max width=0.9\linewidth}
\begin{tabular}{@{}lp{6.3cm}cc@{}}
\toprule
\textbf{Rule} & \textbf{Selected front member} & \textbf{Weights} & \textbf{Extreme}\\
\midrule
GRA\ \cite{Wang2017} 
&
The largest mean grey-relational grade, i.e.\ most similar
to the ideal on each objective & no & yes\\
TOPSIS\ \cite{Wang2017} &
The nearest to the ideal relative to the nadir (Euclidean, on
vector-normalised objectives) & yes & yes\\
FUCA\ \cite{Wang2017} &
The smallest weighted sum of per-objective ranks (ordinal) & yes & yes\\
ASF\ \cite{Wierzbicki1980} 
&
The smallest weighted Chebyshev deviation from the
ideal & yes & no\\
Pseudo-weights\ \cite{Deb2001} 
&
Scaled objectives closest to the ratio $w_\phi:w_\delta$  & yes & no\\
High-Trade-Off\ \cite{Rachmawati2009} %DZ,Blank2020}
&
The knee: largest change of slope
between its two neighbours & no & no\\
Adaptive (here) &
GRA, High-Trade-Off or TOPSIS & via TOPSIS & yes\\
\bottomrule
\end{tabular}
\end{adjustbox}
\end{table}

\begin{figure}[!t]
  \centering
  \includegraphics[width=0.6\textwidth]{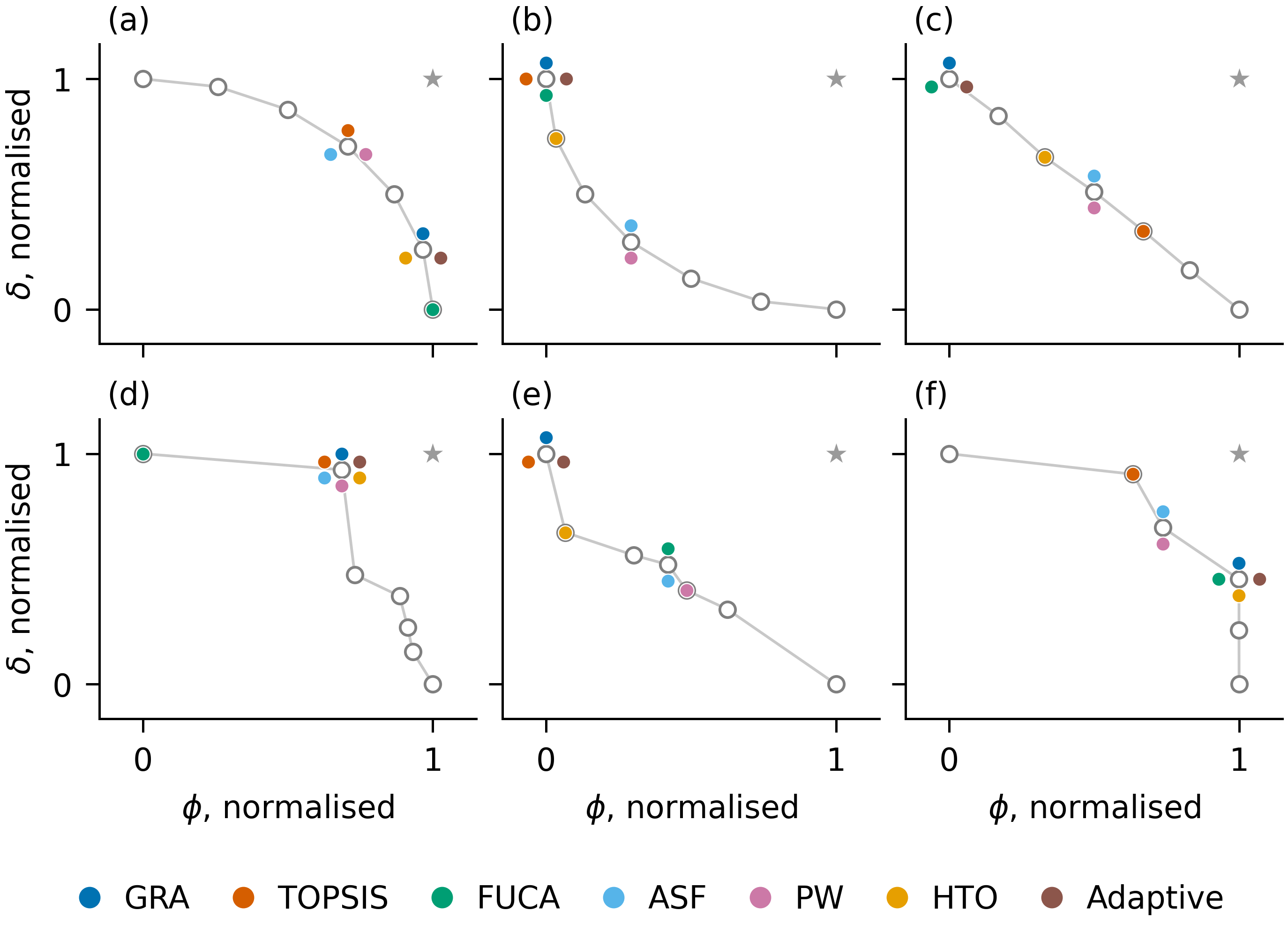}
  \vspace{-2mm}

\caption{Selection from the same front by the seven MCDM rules, on six fronts in the $(\phi,\delta)$ plane (mean fitness gain $\phi$, mean diversity gain $\delta$, both maximised, so the ideal lies in the top-right corner). Open circles are front members; colours denote the configuration selected. The circle corresponding to the \texttt{adaptive} method coincides with the rule it delegates to. Here, (a)--(c) are synthetic fronts and (d)--(f) are fronts recorded on BBOB f10.}
  \label{fig:front-rules}
\end{figure}

TOPSIS, GRA and FUCA are implemented based on 
the comparative study of \cite{Wang2017}, which assessed ten Multi-Criteria Decision Making (MCDM) methods for selecting a single solution from a Pareto front against three criteria: minimal user input, robustness to objectives of very different magnitude (obtained through normalisation), and an algorithm simple enough for a decision maker to interpret. These criteria fit the present setting directly, where the two objectives differ by many orders of magnitude, so the per-objective scaling is essential. That study reports TOPSIS and GRA among the most effective rules.  
ASF, Pseudo-Weights and High-Trade-Off are taken from the pymoo library (\url{https://pymoo.org/mcdm/index.html}). The adaptive rule takes the front member farthest from the chord joining the two extremes of the scaled front: if it is within $0.05$ of the chord, GRA is applied, if it lies above the chord, it beats both extremes under equal weights so HTO is applied, otherwise TOPSIS is applied (details available in the Supplementary Material). 
As each rule encodes a different notion of the best compromise on the front, comparing them isolates the effect of the selection criterion within the otherwise unchanged AOS of \cite{Boks}. Fig.~\ref{fig:front-rules} illustrates how the seven criteria translate into concrete selections. These criteria coincide when the front contains a member that is simultaneously strong on both objectives and diverge otherwise. On panel (a) TOPSIS, ASF and Pseudo-Weights agree on the balanced member near the ideal. GRA, High-Trade-Off and the adaptive rule take the knee closer to the fitness end, and FUCA alone takes the maximum-fitness vertex. The divergence is widest on the panel (b), where no member is strong on both objectives: GRA and FUCA fall on the maximum-diversity vertex, TOPSIS (and the adaptive rule it triggers) on the maximum-fitness vertex, and ASF and Pseudo-Weights on the interior.

\section{Experiments and results}
The experiments address five questions: \textbf{(A)} Does individual-level operator selection beat fixed configurations and uniform allocation? \textbf{(B)} How do the MCDM-based methods compare with Compass? \textbf{(C)} Does the portfolio size matter? \textbf{(D)} How does the conflict between fitness and diversity gains evolve? \textbf{(E)} What does each BCHM contribute to the performance?
 
\noindent\textbf{Setup.} All experiments use SHADE ($NP=100$; rand/1, best/1, and target-to-best/2 mutations; binomial crossover) coupled with AOS over the BBOB suite~\cite{hansen2009bbob} 
($d=20$, $\Omega = [-5, 5]^d$, instance $1$), a budget of $d\cdot10^4$ evaluations per run and a target of $f_{opt}+10^{-8}$. 
We evaluate 105 cases resulting from using: 13 portfolios with 1 BCHM each (S1, $K=3$); 78 portfolios of all distinct unordered 
BCHM pairs (S2, $K=6$); 13 portfolios with 12 BCHMs (S12, $K=36$); the full BCHM portfolio of size 13 (S13, $K=39$). Extending this study beyond chosen portfolio sizes is difficult for combinatorial reasons. We assess portfolio superiority within: each size, between size pairs (13 vs 12, 1 vs 2, 1 vs 12) and across all 105 portfolios.
%\dz{
Each front-selection rule (Table~\ref{tab:rules}) as well as the Compass rule is used for each portfolio, leading to $8\times 105=840$ combinations. On each function, these combinations are ranked by the final error averaged over 30 runs. The results are analysed using a statistical procedure based on the Mann-Whitney test (with Holm's correction), the strategies with similar (statistically indistinguishable) performance are grouped into equivalence classes.%} 

\begin{table}[!t]
\centering
\caption{Ranking of the mean final error per function over the 880 configurations: the 840 combinations of Compass and the seven MCDM rules with the 105 portfolios, the 39 fixed configurations and URA. The left side of the table (marked as 1st): configuration with the lowest mean final error ($^{*}$: the equivalence class of the 1st also contains baselines, FC or URA, as in Fig.~\ref{fig:class_proportions}; on f5, 30 configurations reach a mean final error of 0, 26 of them MCDM-based, 3 Compass and one FC, and one of them is listed). The right side of the table (marked as first significantly worse): the highest-ranked configuration which is significantly worse than the 1st, with its rank (i.e., every configuration ranked above it is statistically tied with the 1st). Method: Compass, \textbf{MCDM rule} or \textit{FC} (fixed configuration, given as mutation and BCHM, binomial crossover). Portfolio: number of BCHMs in the selected portfolio. Fig.~\ref{fig:class_proportions} contains further details on the composition of the top equivalence class.}
\label{tab:hierarchy}
\scriptsize
\setlength{\tabcolsep}{3.5pt}
\begin{tabular}{@{}l llr@{\hspace{1.2em}}llrr@{}}
\toprule
 & \multicolumn{3}{c}{1st} & \multicolumn{4}{c}{First significantly worse} \\
\cmidrule(lr){2-4}\cmidrule(l){5-8}
 & & & Final mean & & & & Final mean \\
$f$ & Method & Portfolio & error & Method & Portfolio & Rank & error \\
\midrule
\multicolumn{8}{@{}l}{\itshape G1: separable}\\
f1 & \textbf{HTO} & S1 (DP) & 8.38e-9$^{*}$ & \textbf{FUCA} & S2 (PR, MT) & 366 & 8.93e-9 \\
f2 & \textbf{Adaptive} & S1 (RF) & 8.30e-9$^{*}$ & \textbf{GRA} & S2 (RF, RB) & 438 & 9.04e-9 \\
f3 & \textbf{FUCA} & S2 (RS, MT) & 9.98e-2 & \textbf{HTO} & S2 (RS, MB) & 29 & 2.33e-1 \\
f4 & \textbf{FUCA} & S1 (PM) & 2.49e0 & \textbf{Adaptive} & S1 (MB) & 59 & 3.37e0 \\
f5 & \textbf{Adaptive} & S1 (PR) & 0$^{*}$ & \textit{FC} & rand/1, PB & 44 & 2.65e-10 \\
\multicolumn{8}{@{}l}{\itshape G2: low/moderate condition number}\\
f6 & \textbf{HTO} & S1 (PM) & 9.42e-9 & \textbf{Adaptive} & S2 (PR, DP) & 317 & 9.69e-9 \\
f7 & \textbf{ASF} & S1 (RS) & 4.91e-1 & \textbf{HTO} & S1 (RS) & 18 & 6.49e-1 \\
f8 & \textbf{TOPSIS} & S2 (WR, RB) & 9.06e-9 & \textbf{Adaptive} & S2 (RS, PM) & 291 & 9.56e-9 \\
f9 & \textbf{PW} & S1 (PB) & 9.33e-9 & \textbf{ASF} & S2 (RF, PB) & 39 & 8.17e-2 \\
\multicolumn{8}{@{}l}{\itshape G3: unimodal, high condition number}\\
f10 & Compass & S1 (TR) & 2.23e0 & Compass & S2 (RS, RF) & 12 & 3.90e0 \\
f11 & Compass & S2 (RS, MB) & 3.95e-8 & Compass & S2 (PM, PB) & 10 & 3.52e-7 \\
f12 & Compass & S2 (RI, MT) & 2.51e-6 & Compass & S2 (RS, WR) & 15 & 3.99e-5 \\
f13 & Compass & S2 (MB, DP) & 9.41e-2 & \textbf{Adaptive} & S2 (TR, MT) & 29 & 1.70e-1 \\
f14 & Compass & S2 (RS, PR) & 2.72e-6 & Compass & S2 (RI, DP) & 16 & 3.54e-6 \\
\multicolumn{8}{@{}l}{\itshape G4: multimodal, adequate global structure}\\
f15 & \textbf{PW} & S1 (DP) & 1.82e1 & \textbf{PW} & S2 (RS, RB) & 43 & 2.09e1 \\
f16 & Compass & S2 (RS, RF) & 1.74e0 & \textbf{FUCA} & S2 (RS, RB) & 30 & 2.24e0 \\
f17 & \textbf{FUCA} & S1 (RS) & 7.90e-3 & \textbf{HTO} & S1 (WR) & 12 & 1.26e-2 \\
f18 & \textbf{ASF} & S1 (RS) & 1.90e-1 & \textbf{PW} & S1 (RS) & 30 & 3.11e-1 \\
f19 & \textbf{HTO} & S2 (PR, WR) & 4.86e-1 & \textbf{FUCA} & S2 (TR, RB) & 97 & 6.19e-1 \\
\multicolumn{8}{@{}l}{\itshape G5: multimodal, weak global structure}\\
f20 & \textit{FC} & rand/1, CO & 2.14e-1$^{*}$ & \textbf{GRA} & S1 (PB) & 2 & 4.12e-1 \\
f21 & \textbf{ASF} & S1 (DP) & 8.12e-9 & \textbf{FUCA} & S2 (RS, RI) & 112 & 8.89e-9 \\
f22 & \textbf{TOPSIS} & S2 (RI, CO) & 5.14e-1 & \textbf{PW} & S2 (PB, CO) & 10 & 5.89e-1 \\
f23 & \textbf{FUCA} & S2 (RB, PB) & 3.06e-1 & \textbf{GRA} & S2 (WR, PB) & 23 & 3.84e-1 \\
f24 & Compass & S2 (MB, PB) & 3.03e1 & \textbf{Adaptive} & S2 (RS, RF) & 75 & 3.45e1 \\
\bottomrule
\end{tabular}
\end{table}

\begin{figure}[!t]
\centering
\includegraphics[width=0.7\textwidth]{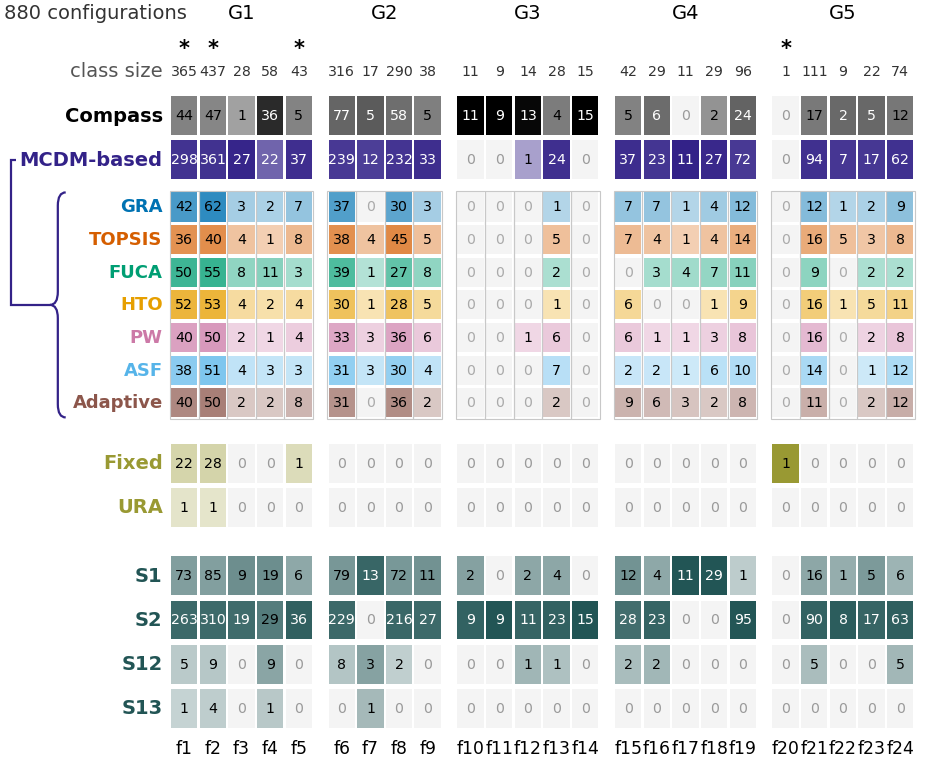}
\vspace{-2mm}
\caption{Composition of the equivalence class of the first place on each function: the first place and every configuration ranked before the first one significantly worse than it, among the 880 configurations (840 combinations, 39 FC and URA). Top row: equivalence class size; $^{*}$: the class contains baselines (fixed or URA). Upper coloured block: number of Compass and MCDM-based combinations in the class; the brace opens the MCDM-based row into the seven rules. Middle coloured block: number of FC and URA in the class; with the upper block. Bottom coloured block: the combinations of the class by operator portfolio size, without FC and URA.
}
\label{fig:class_proportions}
\end{figure}

\textbf{A. Individual-level credit-based selection vs fixed or uniform allocation.} We use two reference strategies to 
isolate individual-level operator selection. 
The first, denoted as \textit{fixed configurations} (FC), reduces the configuration space to a single element: one configuration (one mutation, binomial crossover, one BCHM) is applied to the whole population for the entire run, which gives 39 baselines. The second, \textit{uniform random allocation} (URA), keeps the whole configuration space (three mutations and the full portfolio of 13 BCHMs) and removes only the reward: at every generation, each individual draws one of the 39 configurations uniformly at random, so no reward, quality or probability update takes place. \textcolor{black}{Together with Compass, these baselines act as ablations of the proposed mechanism: FC removes operator selection, URA keeps the configuration space but removes the reward, and Compass replaces the Pareto-based reward with the scalarised credit.} Each of these 40 baselines (39 FC and one URA, which draws among all 39 configurations) was run 30 times on every function, as the 840 combinations, and ranked together with them: Table~\ref{tab:hierarchy} and Fig.~\ref{fig:class_proportions} cover these 880 configurations. Results in Fig.~\ref{fig:class_proportions} convincingly demonstrate the inferiority of URA in our setup: it enters the top equivalence class only on f1 and f2, where it reaches the target in all 30 runs, as do nearly all 880 configurations. As regards FC, it wins only on f20 and is significantly better than each of the 840 combinations and forms the class alone Fig.~\ref{fig:class_proportions}.

\noindent\textbf{B. MCDM approaches and Compass.} 
As follows from  Table~\ref{tab:hierarchy}, the best performance is obtained by MCDM-based strategies on 16 of the 24 functions (f1-f9, f15, f17-f23). Each of the seven rules leads to the best result on at least one function. The Compass rule is on top for all functions in group 3 and for two multimodal functions (f16, f24). On the 4 functions marked with $^{*}$, baselines (FC or URA) belong to the top equivalence class. The first significantly worse configuration (right side of Table~\ref{tab:hierarchy}) is MCDM-based on 19 functions; its rank minus one is the size of the top equivalence class. Fig.~\ref{fig:class_proportions} illustrates, per function, the size of this class as well as its distribution per method, baseline and BCHM portfolio size. 
In the top equivalence class, MCDM-based combinations form the majority on 19 functions and the whole class on f17. On f13, f16 and f24, where Compass is first, they account for 86\%, 79\% and 84\% of the class. On f10, f11 and f14 the class contains only configurations selected by Compass.%} 

\noindent\textbf{C. Influence of \textcolor{black}{BCHM} portfolio sizes.} Of the 840 combinations, 104 (12\%) use an S1 portfolio, 624 (75\%) an S2, 104 (12\%) an S12 and eight (1\%) the S13 portfolio. Yet the first place uses S1 on 12 functions and S2 on 11, never S12 or S13 (FC on f20; Table~\ref{tab:hierarchy}). In the top equivalence class (Fig.~\ref{fig:class_proportions}, bottom block), S1 outnumbers S12 on every function where either is present, S12 and S13 are absent on 12 functions, and S13 appears only on f1, f2, f4 and f7. Smaller portfolios \textcolor{black}{seem to} dominate the class. 

\begin{figure}[!t]
\centering
\includegraphics[width=0.65\textwidth]{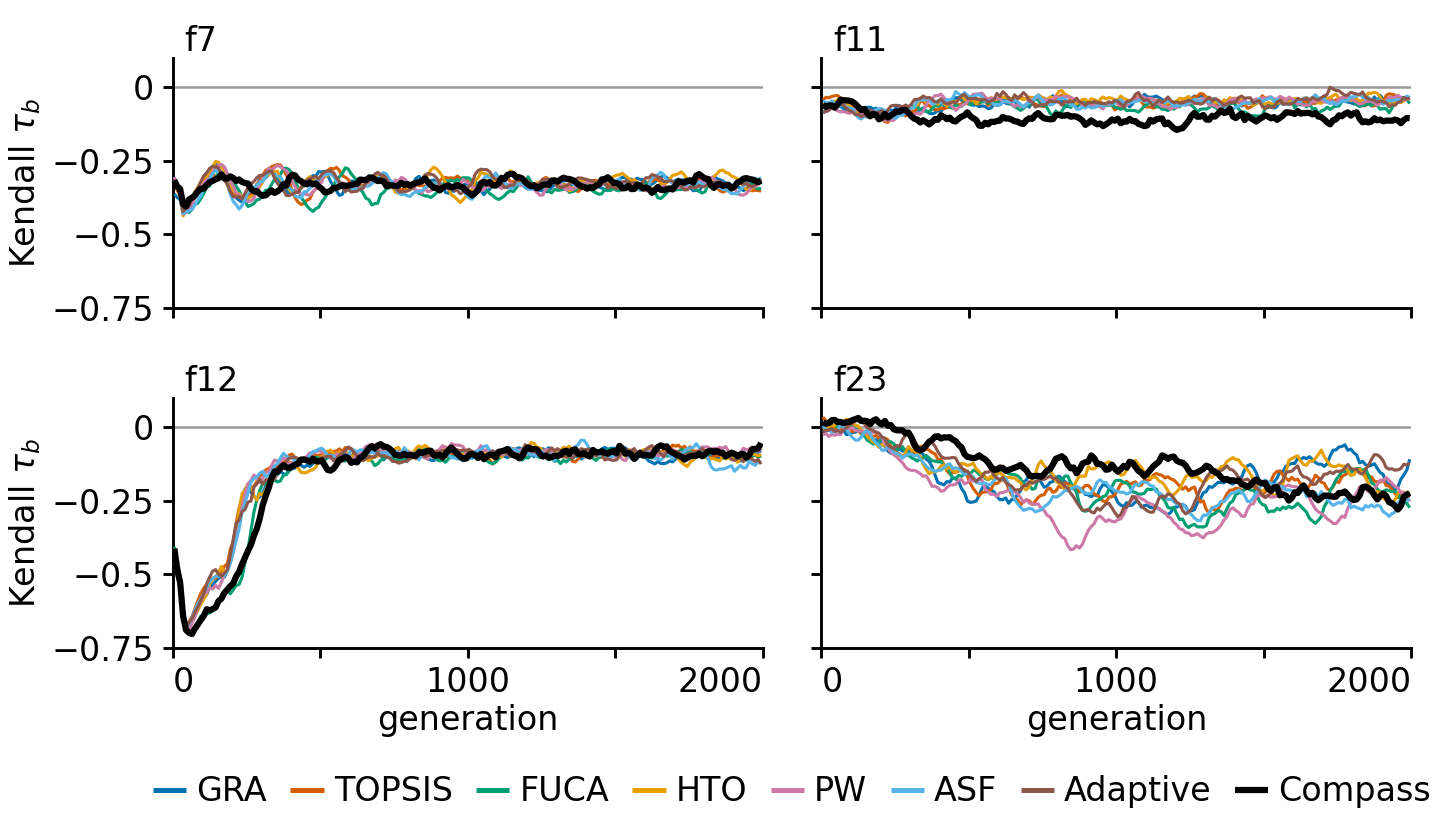}
\vspace{-2mm}
\caption{
Evolution of the conflict within the population on portfolio S13: values of Kendall $\tau_b$ between fitness and diversity gains amongst configurations in use, recorded every tenth generation, averaged over the 30 runs of each method and smoothed over 50 generations. Generations are counted across restarts; 2000 generations of $NP=100$ individuals use the full budget of $2\cdot10^{5}$ evaluations.}
\label{fig:conflict-evolution}
\end{figure}

\noindent\textbf{D. Evolution of conflict in the multiobjectivised setting.}
The disagreement between two gains is quantified by using the Kendall rank correlation coefficient $\tau_b$ between $\phi_k$ and $\delta_k$ over all configurations in use in a generation, including the dominated ones (over the approximated front, the coefficient is $-1$ by construction). Under Compass, $\phi_k$ and $\delta_k$ are only recorded with the aim of \textit{illustrating the conflict}, as no configuration is selected from the front. Conflict occurs across all methods, but different behaviours can be observed for different functions (see Fig.~\ref{fig:conflict-evolution}). It can be remarked that evolution depends on the function rather than the method: it persists (f7, f11), weakens (f23) or strengthens (f12).

\begin{figure}[!t]
\centering
\includegraphics[width=0.7\textwidth]{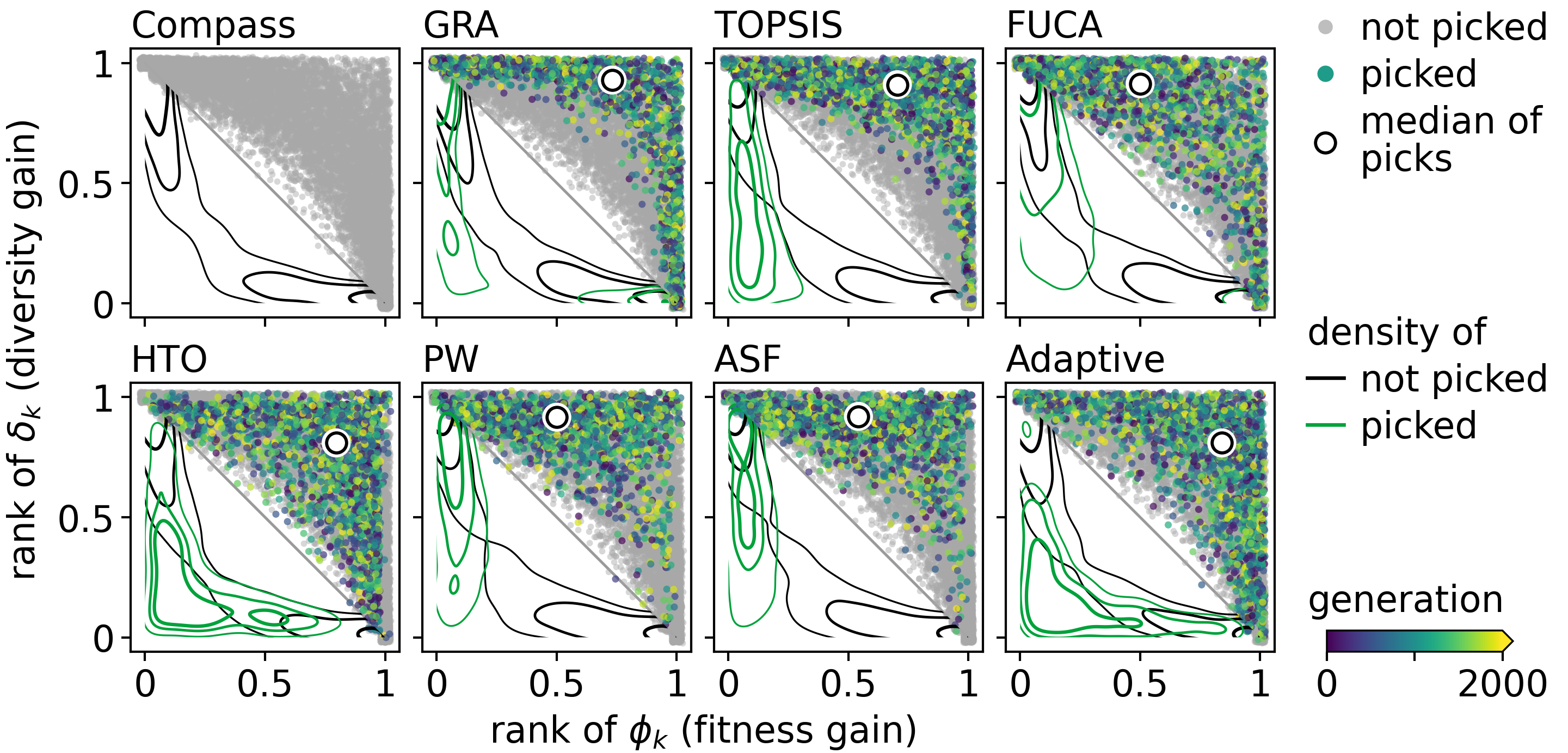}
\vspace{-2mm}
\caption{  
Configurations picked from the front on f7 with S13, one panel per MCDM method. Upper-right triangles: Each point is a non-dominated configuration in one logged generation (every tenth) placed by the rank of its fitness gain and diversity gain, averaged over $I_k$, among the configurations in use in that generation. Grey: not picked, coloured: picked by the rule, with the generation shown in colour and large circle: median pick over generations. 
\textcolor{black}{Lower-left triangles: density contours of the grey (in black) and coloured (in green) points, \textit{mirrored along the diagonal}. Contour lines enclose the densest 25, 50 and 75\% of each group.}
}
\label{fig:cloud-f7}
\end{figure}

On f7 the set of non-dominated configurations (Fig.~\ref{fig:cloud-f7}) looks alike under all eight methods, and the rules differ in the location of the picked configuration. Judging by the median pick (large circles in Fig.~\ref{fig:cloud-f7}), most rules favour diversity, the exceptions being HTO and Adaptive. For instance, ASF, PW and FUCA pick mostly configurations with large diversity gains and 
moderate fitness gains; GRA and TOPSIS select configurations with larger fitness gains at a similar diversity gain, while HTO and Adaptive are the most balanced ones. Function f7 was selected because it is one of the few functions on which a combination with the full portfolio S13 
belongs to the top equivalence class and its conflict stays at the same level throughout the run under every method (Fig.~\ref{fig:conflict-evolution}). 

\begin{figure}[!t]
\centering
\includegraphics[width=0.6\textwidth,trim=0mm 14mm 1mm 0mm,clip]{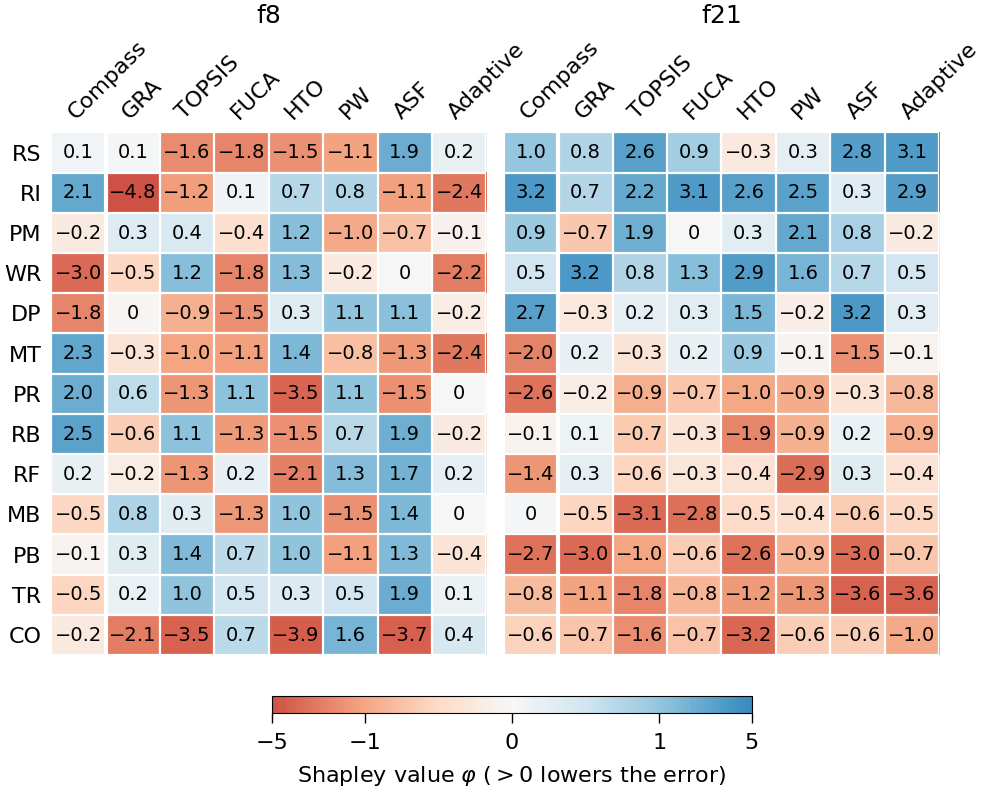}
\includegraphics[height=0.08\textwidth,trim=25mm 0mm 25mm 84mm,clip,angle=90]{Figures/fig_shapley_heatmap_f8_f21_varphi_light.png}
\vspace{-2mm}
\caption{Shapley value $\varphi$ of each BCHM on f8 and f21, under Compass and 7 MCDM methods (blue shows a Shapley value $\varphi>0$: adding the BCHM to a portfolio lowers the mean final error; red shows a Shapley value $\varphi<0$: adding the BCHM to a portfolio raises the mean final error). 
See Fig.~\ref{fig:errors_f8_f21} for further details.
}
\label{fig:shapley_f8_f21}
\end{figure}

\begin{figure}[!t]
\centering
\includegraphics[width=0.9\textwidth]{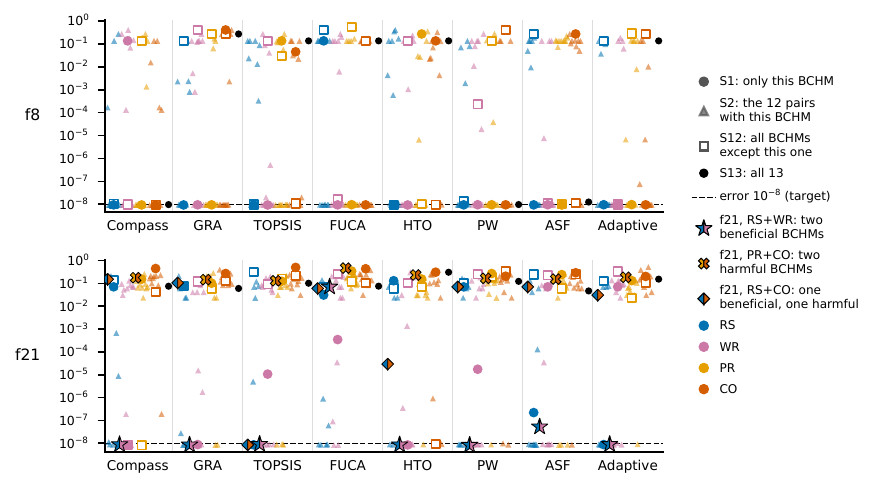}
\vspace{-2mm}
\caption{Mean final error (30 runs, log scale) on f8 and f21 of portfolios with or without RS, WR, PR and CO, per MCDM method. Circle: the BCHM alone; triangles: its pairs; square: all but it; black dot: all 13; dashed line: target $10^{-8}$. On f21: star RS+WR, cross PR+CO, diamond RS+CO.} 
\label{fig:errors_f8_f21}
\end{figure}

\noindent\textbf{E. Approximated contributions of individual BCHMs to the maximal portfolio.} The contribution of an operator (e.g. BCHM) is measured by its Shapley value  
considering that %DZ BCHMs 
the operators are the players of a cooperative game and a coalition, $S$, 
is the portfolio of used operators.
Per credit and function, the value of a coalition is
$v(S)=-\log_{10}(\bar e(S)+10^{-12})$, where $\bar e(S)$ is the mean final error of $S$; one
unit of $v$ is therefore a tenfold smaller error. The Shapley value of BCHM $h$ is its marginal
gain averaged over all orders in which the BCHMs can join the portfolio, as detailed in Eq.~\ref{eq:shapley}:
\begin{equation}\label{eq:shapley}
\varphi_h=\sum_{S\subseteq N\setminus\{h\}}\frac{|S|!\,(n-|S|-1)!}{n!}\bigl[v(S\cup\{h\})-v(S)\bigr].
\end{equation}
A value $\varphi_h>0$ means that $h$ %DZ divides 
reduces the error by a factor of $10^{\varphi_h}$ on average. Together with
$\varphi_0=v(\emptyset)$, the values add up exactly to $v(N)$, the value of the full portfolio, $N$. The experiments are based on KernelSHAP~\cite{Lundberg2017SHAP}.

Fig.~\ref{fig:shapley_f8_f21} illustrates the Shapley value %DZ $\phi$ 
of each of the 13 BCHMs under each method. A blue cell ($\varphi>0$) means that the BCHM divides the mean final error by $10^{\varphi}$ on average; a red cell ($\varphi<0$) means that it multiplies it. 

Fig.~\ref{fig:errors_f8_f21} is read vertically: each point is the mean final error of one combination (log scale; the lower the point, the lower the error), the dashed line marks the target $10^{-8}$. Within the column of a method, the circle (the BCHM alone) and the triangles (the 12 two-BCHM portfolios containing it) give the error with the BCHM, and the square (all BCHMs except it) -- the error without it. In Fig.~\ref{fig:shapley_f8_f21} on f21, the Shapley values of RS and WR are positive, in contrast to PR and CO. Similarly, RS and WR lower the error (in every column the circles of PR and CO lie above those of RS and WR). The marked pairs confirm this: RS+WR (star) reaches the target under six methods, PR+CO (cross) under none and RS+CO (diamond) only under TOPSIS. On f8, the effect of a BCHM changes direction with the method: removing, e.g., Projection raises the error under Compass, FUCA, PW and Adaptive but lowers it under TOPSIS and HTO.

\section{Conclusions}\label{sec:conclusions}
The results demonstrate the benefits of individual-level, credit-based operator selection over both uniform random allocation and fixed operator configurations. MCDM-based methods outperform Compass on the \textcolor{black}{most} of BBOB functions, highlighting the advantages of genuine multiobjectivisation. An exception is the class of unimodal functions with high conditioning, where Compass performs better -- investigating this will constitute our future work.

Nevertheless, no single MCDM method, including our new adaptive rule, emerges as a clear winner. Many high-performing portfolios achieve statistically indistinguishable results, forming large top equivalence classes (of mean and median sizes 87 and 29). Portfolios in these classes differ in MCDM methods,sizes, and composition. Composition varies considerably across BBOB functions and groups, although smaller portfolios are more prevalent.

Beyond the superior performance of SHADE variants with diversity-driven individual-level AOS, the conflict observed between the two objectives, which varies across functions, is a precondition for multiobjectivisation. Finally, Shapley values reveal that the contributions of individual operators to the maximal portfolio depend on both the problem landscape and selection method, with some functions showing consistent preferences for particular operators and others exhibiting interactions between operators and selection methods. 
\textcolor{black}{These conclusions are restricted to the studied setting: SHADE, $d=20$, instance 1 of each BBOB function, a budget of $10^4\cdot d$ evaluations and portfolios of 1, 2, 12 and 13 BCHMs. Future work will also compare the proposed selection with a Compass whose angle theta varies during the run ~\cite{diTollo2015}}.

\begin{credits}
\subsubsection{\ackname} Special thanks to Teodora Ene for being such a wonderful baby and enabling her mother to remain scientifically productive.
\end{credits}

\bibliographystyle{splncs04}
\bibliography{biblio}
%\bibliography{biblio-no-DOI}

\end{document}

%% file: bchm_det_tikz_new.tex
\providecommand{\bchmunit}{0.8cm}%
\providecommand{\bchmnodescale}{1}%
\providecommand{\bchmtrim}{0}%

\providecommand{\bchmlegend}{1}%
\providecommand{\bchmkeyfont}{\footnotesize}%
\providecommand{\bchmlinescale}{1}%
\pgfmathsetlengthmacro\bchmarrowlen{1.8mm*\bchmlinescale}%
\pgfmathsetlengthmacro\bchmlwS{0.9pt*\bchmlinescale}%
\pgfmathsetlengthmacro\bchmlwD{1.1pt*\bchmlinescale}%
\begin{tikzpicture}[x=\bchmunit,y=\bchmunit,
    every node/.append style={scale=\bchmnodescale},
    point/.style    = {circle, draw=#1, inner sep=0.068cm, fill=#1, color=#1,
                       node contents={}},
    bigpoint/.style = {circle, draw=#1, inner sep=0.095cm, fill=#1, color=#1,
                       node contents={}},
    ring/.style     = {circle, draw=black!65, fill=white, line width=0.5pt,
                       inner sep=0.05cm, node contents={}},
    sq/.style       = {rectangle, draw=black!65, fill=white, line width=0.5pt,
                       inner sep=0.085cm, node contents={}},
    corrS/.style    = {-{Latex[length=\bchmarrowlen]}, line width=\bchmlwS, #1},
    corrD/.style    = {-{Latex[length=\bchmarrowlen]}, densely dotted,
                       line width=\bchmlwD, #1},
    anchorline/.style = {black!45, dashed, dash pattern=on 1.3pt off 1.7pt,
                       line width=0.4pt},
    key/.style      = {font=\scriptsize, anchor=west, inner sep=1.4pt}]

\definecolor{colPR}{rgb}{0.5529411764705883, 0.6274509803921569, 0.7960784313725490} 
\definecolor{colRF}{rgb}{0.9882352941176471, 0.5529411764705883, 0.3843137254901961} 
\definecolor{colWR}{rgb}{0.9058823529411765, 0.5411764705882353, 0.7647058823529411}
\definecolor{colMT}{rgb}{0.8980392156862745, 0.7686274509803922, 0.5803921568627451} 
\definecolor{colTR}{rgb}{0.1058823529411765, 0.4705882352941176, 0.2156862745098039}
\definecolor{colMB}{rgb}{0.6509803921568628, 0.4627450980392157, 0.1137254901960784}
\definecolor{colPM}{rgb}{0.4588235294117647, 0.4392156862745098, 0.7019607843137254}
\definecolor{colPB}{rgb}{0.1294117647058824, 0.4000000000000000, 0.6745098039215687}
\definecolor{colCO}{rgb}{0.3803921568627451, 0.3803921568627451, 0.3803921568627451}
\definecolor{colInf}{HTML}{D7191C} % infeasible point

\ifnum\bchmtrim=1
  \def\xmin{-5.2}\def\ymin{-1.0}\def\ymax{10.4}
  \ifnum\bchmlegend=1 \def\xmax{16.6}\else \def\xmax{10.8}\fi
\else
  \def\xmin{-5}\def\ymin{-1}\def\ymax{10}
  \ifnum\bchmlegend=1 \def\xmax{17}\else \def\xmax{11}\fi
\fi

% grid and feasible domain
\draw[black!13, line width=0.15pt, step=1] (\xmin,\ymin) grid (\xmax,\ymax);
\fill[green!70, opacity=0.1] (0,0) rectangle (8,8);
\draw[black!55, line width=0.35pt] (0,0) rectangle (8,8);

% axes, with tick marks; the labels sit off the grid lines
\draw[->] (0,0) -- (10.5,0) node[below] {$x_1$};
\draw[->] (0,0) -- (0,9.5) node[left] {$x_2$};
\foreach \t/\lab in {0/-5,8/5}{
  \draw[line width=0.4pt] (\t,0) -- (\t,-0.18);
  \draw[line width=0.4pt] (0,\t) -- (-0.18,\t);
  \node[anchor=north, fill=white, inner sep=1pt] at (\t,-0.22) {$\lab$};
  \node[anchor=east,  fill=white, inner sep=1pt] at (-0.22,\t) {$\lab$};}

\ifnum\bchmtrim=1 \ifnum\bchmlegend=1
  \path (4,\ymax) node[anchor=south, inner sep=2pt] {\phantom{only $x_2$ out}};
\fi\fi

\node (x)   at (6,1)   [bigpoint=black];
\node (mid) at (4,4)   [ring];
\node (bas) at (5,2.8) [sq];
\node        at (5,2.8) [circle, draw=colCO, fill=colCO, color=colCO,
                          inner sep=0.042cm, node contents={}];
\node (y)   at (10,9)    [bigpoint=colInf];
\node (yp)  at (-4.5,5.5) [bigpoint=colInf];

\draw[anchorline] (mid) -- (y);   \draw[anchorline] (bas) -- (y);
\draw[anchorline] (mid) -- (yp);  \draw[anchorline] (bas) -- (yp);

\node (PR2) at (8,8)         [point=colPR];
\node (TR2) at (6.48,7.48)   [point=colTR];
\node (PM2) at (8,7.3333)    [point=colPM];
\node (RF2) at (6,7)         [point=colRF];
\node (PB2) at (8,6.52)      [point=colPB];
\node (MB2) at (6.5,5.4)     [point=colMB];
\node (MT2) at (7,4.5)       [point=colMT];
\node (WR2) at (2,1)         [point=colWR];

\draw[corrS=colWR] (y) to[out=-90,in=60,looseness=0.7]   (WR2);
\draw[corrS=colCO] (y) to[out=-74,in=26,looseness=0.9]   (bas);
\draw[corrS=colMT] (y) to[out=-84,in=46]                 (MT2);
\draw[corrS=colMB] (y) to[out=-114,in=6]                 (MB2);
\draw[corrS=colRF] (y) to[out=172,in=92]                 (RF2);
\draw[corrS=colTR] (y) to[out=-157,in=63]                (TR2);
\draw[corrS=colPR] (y) to[out=-138,in=27]                (PR2);
\draw[corrS=colPM] (y) to[out=-125,in=40]                (PM2);
\draw[corrS=colPB] (y) to[out=-119,in=51]                (PB2);

\node (PR1) at (0,5.5)       [point=colPR];
\node (MB1) at (2.5,5.5)     [point=colMB];
\node (MT1) at (3,5.5)       [point=colMT];
\node (WR1) at (3.5,5.5)     [point=colWR];
\node (TR1) at (4.02,5.5)    [point=colTR];
\node (RF1) at (4.5,5.5)     [point=colRF];
\node (PM1) at (0,4.7059)    [point=colPM];
\node (PB1) at (0,4.2211)    [point=colPB];

\draw[corrD=colPR] (yp) to[out=12,in=168]                 (PR1);
\draw[corrD=colMB] (yp) to[out=30,in=125,looseness=0.85]  (MB1);
\draw[corrD=colMT] (yp) to[out=40,in=112,looseness=0.85]  (MT1);
\draw[corrD=colWR] (yp) to[out=48,in=102,looseness=0.85]  (WR1);
\draw[corrD=colTR] (yp) to[out=55,in=94,looseness=0.85]   (TR1);
\draw[corrD=colRF] (yp) to[out=62,in=86,looseness=0.85]   (RF1);
\draw[corrD=colPM] (yp) to[out=-18,in=172]                (PM1);
\draw[corrD=colPB] (yp) to[out=-32,in=176]                (PB1);
\draw[corrD=colCO] (yp) to[out=-40,in=178]                (bas);

% =============== legend ================================================
\ifnum\bchmlegend=1
\pgfmathsetmacro\bchmlegscale{(\bchmunit)/(0.8cm)/\bchmnodescale}
\begin{scope}[shift={(5.8,7.55)}, % <-- (x,y): legend moved, it sits  in the right of y
               every node/.append style={scale=\bchmlegscale}]

\fill[white] (5.5,-1.15) rectangle (10.5,-5.95);
\draw[black!35, line width=0.3pt] (5.5,-1.15) rectangle (10.5,-5.95);

\node at (5.8,-1.48) [bigpoint=colInf];
\node[key] at (6.0,-1.48) {infeasible point};

\node at (5.8,-1.82) [bigpoint=black];
\node[key] at (6.0,-1.82) {target $\bm x_i$};

\node at (5.8,-2.16) [sq];
\node[key] at (6.0,-2.16) {base $\bm x_{r_1}$};

\node at (5.8,-2.50) [ring];
\node[key] at (6.0,-2.50) {domain midpoint};

\foreach \i/\c/\n in {
    0/colPR/{\makebox[2.4em][l]{PR}projection},
    1/colRF/{\makebox[2.4em][l]{RF}reflection},
    2/colWR/{\makebox[2.4em][l]{WR}wrapping},
    3/colTR/{\makebox[2.4em][l]{TR}transformation},
    4/colMT/{\makebox[2.4em][l]{MT}midpoint target},
    5/colMB/{\makebox[2.4em][l]{MB}midpoint base},
    6/colPM/{\makebox[2.4em][l]{PM}projection to midpoint},
    7/colPB/{\makebox[2.4em][l]{PB}projection to base},
    8/colCO/{\makebox[2.4em][l]{CO}conservatism}
}{
    \node at (5.8,{-2.92-0.34*\i}) [point=\c];
    \node[key] at (6.0,{-2.92-0.34*\i}) {\n};
}
\end{scope}
\fi
\ifnum\bchmlegend=2
\pgfmathsetmacro\bchmkeyunscale{1/\bchmnodescale}
\begin{scope}[shift={(\xmax+0.7,7.4)}, x=1cm, y=1cm,
               key2/.style={font=\bchmkeyfont, anchor=west, inner sep=1pt,
                            scale=\bchmkeyunscale}]
\node at (0,0)     [bigpoint=colInf]; \node[key2] at (0.16,0)     {infeasible mutant};
\node at (0,-0.36) [bigpoint=black];  \node[key2] at (0.16,-0.36) {target $\bm x_i$};
\node at (0,-0.72) [sq];              \node[key2] at (0.16,-0.72) {base $\bm x_{r_1}$ (rand/1)};
\node at (0,-1.08) [ring];            \node[key2] at (0.16,-1.08) {domain midpoint};
\foreach \i/\c/\n in {
    0/colPR/{\makebox[2.2em][l]{PR}projection},
    1/colRF/{\makebox[2.2em][l]{RF}reflection},
    2/colWR/{\makebox[2.2em][l]{WR}wrapping},
    3/colTR/{\makebox[2.2em][l]{TR}transformation},
    4/colMT/{\makebox[2.2em][l]{MT}midpoint target},
    5/colMB/{\makebox[2.2em][l]{MB}midpoint base},
    6/colPM/{\makebox[2.2em][l]{PM}projection to midpoint},
    7/colPB/{\makebox[2.2em][l]{PB}projection to base},
    8/colCO/{\makebox[2.2em][l]{CO}conservatism}
}{
    \node at (0,{-1.56-0.36*\i}) [point=\c];
    \node[key2] at (0.16,{-1.56-0.36*\i}) {\n};
}
\end{scope}
\fi
\end{tikzpicture}%